\documentclass[letterpaper]{article} % DO NOT CHANGE THIS
\usepackage{aaai2027}  % DO NOT CHANGE THIS
\usepackage[hyphens]{url}  % DO NOT CHANGE THIS
\usepackage{graphicx} % DO NOT CHANGE THIS
\usepackage{natbib}  % DO NOT CHANGE THIS AND DO NOT ADD ANY OPTIONS TO IT
\usepackage{caption} % DO NOT CHANGE THIS AND DO NOT ADD ANY OPTIONS TO IT
\usepackage{algorithm}
\usepackage{algorithmic}
\usepackage{amsmath}
\usepackage{amssymb}
\usepackage{amsthm}
\newtheorem{lemma}{Lemma}
\newtheorem{proposition}[lemma]{Proposition}
\newtheorem{corollary}[lemma]{Corollary}
\theoremstyle{definition}
\newtheorem{remark}{Remark}
\DeclareMathOperator{\tr}{tr}

\usepackage{newfloat}
\usepackage{listings}
\DeclareCaptionStyle{ruled}{labelfont=normalfont,labelsep=colon,strut=off} % DO NOT CHANGE THIS
\floatstyle{ruled}
\newfloat{listing}{tb}{lst}{}
\floatname{listing}{Listing}

\usepackage{booktabs}

\title{Continual Learning via Activation Modulation}
\author{
    Shlok Mehendale\textsuperscript{$\dagger$},
    Soumava Paul,
    Prakhar Kaushik,
    Shravan S. Chaudhari\textsuperscript{*},
    Alan Yuille\thanks{Equal Advising}
}
\affiliations{
    Department of Computer Science,
    Johns Hopkins University, USA\\
}

\begin{document}

\maketitle
\begingroup
\renewcommand{\thefootnote}{\ensuremath{\dagger}}
\footnotetext{Contact: \texttt{smehend3@jh.edu}}
\endgroup

\begin{abstract}
Continual learning methods often preserve earlier performance by constraining parameter updates, but the internal changes that account for forgetting and the information preserved by such constraints remain incompletely characterized. We study task-loss gradients at intermediate activations as a way to diagnose these changes and constrain subsequent learning in pretrained transformers. In BERT, restoring gradient-selected directions recovers 72--93\% of lost accuracy while accounting for only 7--12\% of activation drift under full fine-tuning. A local analysis derives a worst-case first-order sensitivity bound and examines how feature learning limits its accuracy. During subsequent training, constraining these directions reduces average forgetting by 22\% on the 15-task Long Sequence benchmark with Qwen3-1.7B, relative to unconstrained training. On ConCon, gradient projection improves earlier-task accuracy, while unconfounded accuracy remains near chance. Together, these findings connect an intervention-based diagnosis of forgetting to a training-time constraint without replay.\end{abstract}

\section{Introduction}
In continual learning, forgetting is commonly measured by evaluating a model on an earlier task after it has learned subsequent tasks. Interpreting that measure is difficult when several tasks share a prediction rule but each task also contains a feature correlated with its label. A model may rely on either the shared rule or
a task-specific correlation, with different consequences when these correlations change. We study which changes to intermediate activations matter for earlier-task predictions and whether constraining them can reduce forgetting.

Continual-learning methods constrain parameter updates through parameter-importance estimates or gradient projections~\citep{kirkpatrick2017ewc,saha2021gpm,
farajtabar2020ogd}. Recent work identifies low-dimensional shared weight subspaces across tasks and datasets, with subsequent work exploring their use for continual adaptation through low-rank weight updates~\citep{kaushik2025uws,kaushik2026share}. Weight-based measures alone do not identify which input features support a task's predictions. We therefore study task dependence at intermediate activations. An activation $h = f(x; W)$ reflects both the input distribution and the weights, so a shared model may represent different task inputs differently. This representation-level view makes task dependence explicit in the model's computation.

\citet{anthes2025keep} study task-relevant activation directions, while sparse autoencoders provide interpretable decompositions of transformer activations
~\citep{cunningham2023sparse}, with recent work exploring them for continual adaptation
~\citep{zhang2026saefd,ning2026weights}.

Our approach constructs an empirical Fisher matrix from gradients of the observed task loss with respect to an intermediate activation. Its leading eigenvectors identify directions along which activation changes most affect the task loss. We use these directions both to constrain subsequent learning and to diagnose forgetting post-hoc through activation restoration. EFC~\citep{magistri2024efc} also uses gradient outer products but measures output sensitivity at classifier features using model-predicted class log-probabilities. Despite this difference, the directions selected by the two methods show substantial overlap (0.78--0.92) and similar restoration. Our contribution is the use of task-loss sensitivity for intervention-based diagnosis and training.

We further develop a local theoretical analysis and evaluate the training intervention across BERT, Qwen3-1.7B, and ViT-B/16. We examine this distinction using ConCon, which studies sequential tasks with a shared rule and changing confounders~\citep{busch2025where}. Unlike approaches that explicitly learn domain-invariant representations~\citep{janetzky2026invariant}, we study what information is retained by directions selected for earlier-task loss. Our results show that this does not necessarily preserve the shared rule when confounding relations change.

\begin{figure*}[t!]
  \centering
  \includegraphics[width=0.8\textwidth]{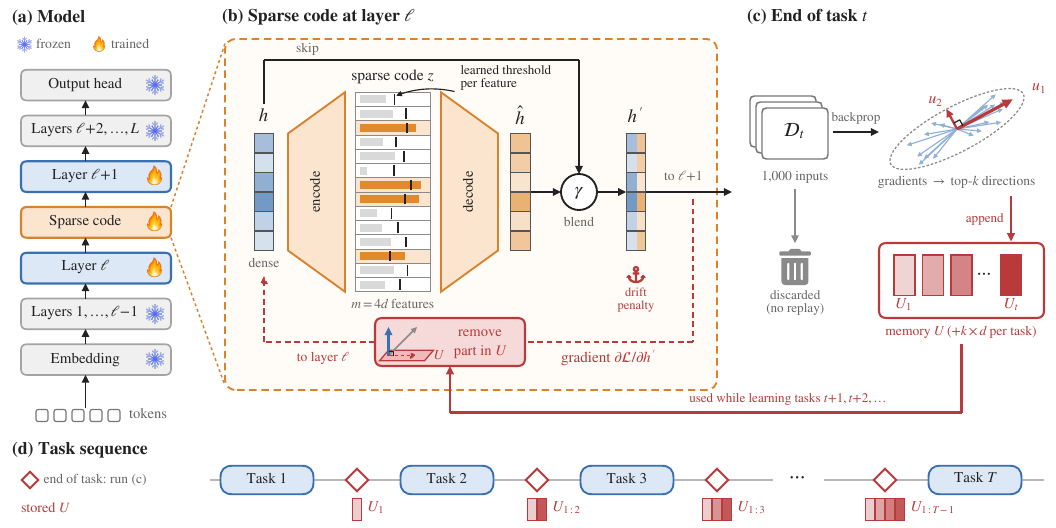}
  \caption{\textbf{Overview.} (a)~A sparse code is inserted after layer $\ell$. (b)~The encoder expands the hidden state $h$ into $m=4d$ features. A feature is active only when its pre-activation passes its own learned threshold, so few features fire. The decoder maps the code back to $\hat h$ and a learned gate $\gamma$ blends $\hat h$ with $h$. (c--d) At each task end, the top-$k$ eigenvectors of the task-loss gradient second-moment matrix are added to the orthonormal basis $U$. Over the task sequence $U$ grows by $k\times d$ values per task and no data from earlier tasks are kept.}
    \label{fig:arch}
\end{figure*}

% Old Figure 1 (pipeline), kept for reference:
% \begin{figure*}[t]
%   \centering
%   \includegraphics[width=\textwidth]{pipeline.pdf}
%   \caption{\textbf{Continual learning with gradient subspace protection.} (1)~Task $t$ is learned from its dataset $\mathcal{D}_t$ alone. (2)~The gradients $g=\partial\mathcal{L}_t/\partial h'$ at the module output concentrate along a few directions. The top-$k$ eigenvectors of $G_t=\sum g g^{\top}$ form the basis $U_t$, which is stored while $\mathcal{D}_t$ is discarded. (3)~When task $t{+}1$ is learned its gradient $g$ splits into a part $UU^{\top}g$ inside the protected subspace and a part $(I-UU^{\top})g$ orthogonal to it. Only the orthogonal part updates the model, so the update avoids the directions to which earlier tasks are most sensitive. (Bottom)~The stored basis grows by one block of $k\times d$ values after each task, and no data from earlier tasks are kept.}
%     \label{fig:pipeline}
% \end{figure*}

\section{Problem Setup}
A model is trained on tasks $1, \dots, T$ in sequence. Task $t$ has a dataset $\mathcal{D}_t$ and a loss $\mathcal{L}_t$. Only $\mathcal{D}_t$ is available while task $t$ is learned, and no examples from earlier tasks are stored or replayed. Let $A_{i,j}$ be the test accuracy on task $j$ after training on task $i$. We report the final accuracy $\frac{1}{T}\sum_{j} A_{T,j}$ and the forgetting $\frac{1}{T-1}\sum_{j<T} (A_{j,j} - A_{T,j})$, the average number of points lost per earlier task. In pre-trained transformers only layers $\ell$ and $\ell+1$ are trained unless stated otherwise. Each task either has its own linear classifier or is posed as text and answered through the frozen output layer of the model without the identity of the task. In both cases, the task-specific mapping from the final activations to the output is fixed after the task is learned. Forgetting in our evaluation therefore reflects changes in the activations supplied to these fixed mappings.

\section{Method}

% Old Figure 2 (architecture), kept for reference:
% \begin{figure*}[t]
%   \centering
%   \includegraphics[width=\textwidth]{arch.pdf}
%   \caption{\textbf{Architecture.} (a)~A sparse autoencoder is inserted after layer $\ell$ of a pre-trained transformer. Only layers $\ell$ and $\ell{+}1$ and the module are trained. (b)~The encoder maps the hidden state $h$ to a non-negative sparse code $z=\max(0,(h-b)W_{\mathrm{enc}}+c-\tau)$ with a learned threshold $\tau$ per coefficient. The decoder reconstructs $\hat h = zW_{\mathrm{dec}}+b$ from $m=4d$ unit-norm atoms. The module outputs $h'=h+\gamma(\hat h-h)$ with a learned gate $\gamma=\sigma(\rho)$. In the backward pass the gradient $\partial\mathcal{L}/\partial h'$ is projected onto the orthogonal complement of the stored basis $U$ before it reaches the module and layer $\ell$. A penalty on the drift of $h'$ along $U$ complements the projection, and its weight $\lambda$ is set by dual ascent. (c)~At the end of task $t$ the gradients of its loss on 1,000 of its inputs give $G_t=\sum g g^{\top}$. The top-$k$ eigenvectors of $G_t$ are appended to $U$ and the inputs are discarded. Memory therefore grows by $k\times d$ values per task and no data are replayed.}
%     \label{fig:arch}
% \end{figure*}

After transformer layer $\ell$, we splice a sparse autoencoder into the architecture that maps each token activation $h\in\mathbb{R}^d$ to $m$ feature coefficients. The encoder applies learned per-feature thresholds \cite{vaease} to obtain a sparse code $z\in\mathbb{R}^m$, which the decoder maps back to the $d$-dimensional model space. A learned gate blends this reconstruction with $h$ to produce the module output $h'$, which ensures that the model slowly builds confidence in the sparse reconstructions during training. We also evaluate a dense adapter as a control. 

At the end of each task $t$, we estimate the activation-space empirical Fisher matrix from task-loss gradients on 1,000 inputs. For each token output $h'_{x,i}$, let
$g_{x,i}=\nabla_{h'_{x,i}}\mathcal L_t(x)$. We form the gradient second-moment matrix
\[
G_t=\sum_{x\in\mathcal S_t}\sum_i
g_{x,i}g_{x,i}^{\top},
\]
where $\mathcal S_t\subset\mathcal D_t$ is the sampled input set. The top-$k$ eigenvectors of $G_t$ are appended to $U$, an orthonormal matrix whose columns contain the directions retained from earlier tasks. (Figure~\ref{fig:arch}(c)--(d)). Only the resulting directions are stored and the sampled inputs are discarded.

During subsequent-task training, we use two components to limit changes along $U$. Guide projects the task-loss gradient at the module output away from the directions in $U$:
\[
\nabla_{h'}\mathcal{L}_t
\leftarrow
(I-UU^\top)\nabla_{h'}\mathcal{L}_t.
\]
Protect penalizes module-output drift along $U$ relative to a frozen copy of the module, including its VAEase parameters and gate, saved at the end of the previous task.
Both copies are evaluated on the same current-task inputs.
We define the normalized drift penalty as
\[
r_P =
\frac{
\mathbb{E}\left[
\|U^\top(h'_{\mathrm{live}}-h'_{\mathrm{snap}})\|^2
\right]
}{
\mathbb{E}\left[
\|U^\top(h'_{\mathrm{snap}}-\bar h'_{\mathrm{snap}})\|^2
\right]
}
-\epsilon_{\mathrm{dir}},
\]
where $\bar h'_{\mathrm{snap}}$ is the mean snapshot output and $\epsilon_{\mathrm{dir}}=0.05$ is the allowed relative drift.
The resulting training objective is
\[
\mathcal{L}_{\mathrm{train}}
=
\mathcal{L}_t
+\operatorname{MSE}(\hat{x},h)
+\kappa D_{\mathrm{KL}}
+\frac{1}{2}\operatorname{MSE}(h_8,h_{8,\mathrm{pre}})
+\lambda_P r_P,
\]
where $\lambda_P$ is updated through projected dual ascent:
\[
\lambda_P \leftarrow
\operatorname{clip}\left(
\lambda_P+0.005\frac{r_P}{\epsilon_{\mathrm{dir}}},
0.3,10
\right).
\]

To analyze how changes in the module affect earlier-task performance, consider an input from an earlier task $t$. Let $H^{(t)}$ and $H^{(T)}$ denote the sequences of module outputs at the end of task $t$ and after the final task, respectively. Let $\phi^{(s)}(H)$ denote the loss on task $t$ evaluated using module outputs $H$ and the downstream parameters from checkpoint $s$. For each token position $i$, let $\delta_i = h_i'^{(T)}-h_i'^{(t)}$ denote the activation change and $g_i = \nabla_{h_i'}\phi^{(t)}(H^{(t)})$ the earlier-task loss gradient.

%Let $h'^{(t)}$ be the output of the module when training on task $t$ ended and $h'^{(T)}$ its output after the final task. For $U \in \mathbb{R}^{d \times k}$ with orthonormal columns we use activation patching~\citep{zhangnanda2024patching} to run the final model on the inputs of task $t$ with
%\[
 % h' \leftarrow h'^{(T)} - \bigl(h'^{(T)} - h'^{(t)}\bigr)\,UU^{\top}
%\]
%and measure the share of forgetting undone
%\[
 % \rho(U) = \frac{A^{U}_{T,t} - A_{T,t}}{A_{t,t} - A_{T,t}},
%\]
%where $A^{U}_{T,t}$ is the accuracy of the final model under the patch. It measures the fraction of lost accuracy recovered by restoring activations in $\mathrm{span}(U)$.

%To analyze this intervention, fix an input of an earlier task $t$. Let $H^{(t)}$ and $H^{(T)}$ denote its sequences of module outputs at the end of task $t$ and after the final task, respectively. Let $\phi^{(s)}(H)$ be the loss for task $t$ evaluated with activations $H$ and downstream parameters from checkpoint $s$. Define $\delta_i=h_i'^{(T)}-h_i'^{(t)}$ and $g_i=\nabla_{h_i'}\phi^{(t)}(H^{(t)})$. The loss change admits the following decomposition.

\begin{figure}[t!]
  \centering
  \includegraphics[width=\columnwidth]{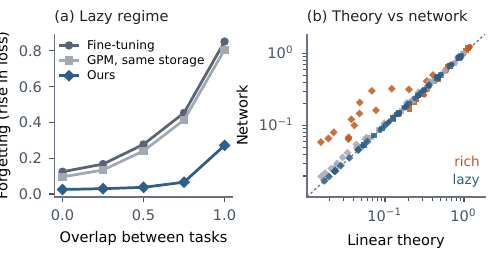}
  \caption{Two-layer network and its linearization after task one. (a)~In the lazy regime, forgetting grows with task overlap under fine-tuning and equal-storage GPM, but remains low when gradients are projected away from loss-sensitive directions. Theory (dashed) matches the network. (b)~Theory versus network across runs. It matches the lazy regime and underestimates forgetting in the rich regime.}
  \label{fig:toy}
\end{figure}

\begin{lemma}[Loss decomposition]\label{lem:decomp}
For any orthonormal basis $U$ and $P=UU^\top$,
\begin{equation}\label{eq:decomp}
  \phi^{(T)}(H^{(T)})-\phi^{(t)}(H^{(t)})
  = C_{\mathrm{up}}+C_U+C_\perp+R,
\end{equation}
where $C_{\mathrm{up}}=\phi^{(T)}(H^{(T)})-\phi^{(t)}(H^{(T)})$,
$C_U=\sum_i g_i^\top P\delta_i$,
$C_\perp=\sum_i g_i^\top(I-P)\delta_i$, and
$R=\phi^{(t)}(H^{(T)})-\phi^{(t)}(H^{(t)})-\sum_i g_i^\top\delta_i$.

Here $C_{\mathrm{up}}$ captures the change in the downstream function, $C_U$ and $C_\perp$ are the first-order contributions from activation drift inside and outside $\mathrm{span}(U)$, and $R$ is the Taylor remainder. The decomposition follows by adding and subtracting $\phi^{(t)}(H^{(T)})$. The full derivation and the integral form of the Taylor remainder are given in Appendix~\ref{app:theory}.
\end{lemma}

Lemma 1 separates the first-order contribution of activation changes inside $U$ from those outside it. While Guide and Protect target changes along $U$, activation changes outside $U$ can still increase the earlier-task loss. We therefore ask how to choose $U$ to limit this contribution. The following result shows that the leading eigenvectors of $G_t$ minimize a worst-case bound on the first-order loss change for a fixed subspace dimension and activation-drift budget.

\begin{proposition}[Worst-case first-order sensitivity]
Let $\mathcal{S}_t$ be a finite set of inputs from task $t$,
and let $G_t$ be the gradient second-moment matrix computed
over these inputs. Write
\[
\langle g,\delta\rangle
:=\sum_{x\in\mathcal{S}_t}\sum_i
g_i(x)^\top\delta_i(x),
\qquad
\|\delta\|^2
:=\sum_{x\in\mathcal{S}_t}\sum_i
\|\delta_i(x)\|^2.
\]
Among matrices $U\in\mathbb{R}^{d\times k}$ with orthonormal
columns, the top-$k$ eigenvectors of $G_t$ minimize
\[
\min_{U^\top U=I_k}
\max_{\substack{U^\top\delta_i(x)=0\\\|\delta\|\leq B}}
|\langle g,\delta\rangle|
=
B\sqrt{\sum_{j=k+1}^{d}\lambda_j(G_t)},
\]
where $B$ is the displacement budget and $\lambda_j(G_t)$
are the eigenvalues in descending order.
\end{proposition}

\noindent\textit{Proof sketch.}
Since $U^\top\delta_i(x)=0$, we have
\[
g_i(x)^\top\delta_i(x)
=
((I-UU^\top)g_i(x))^\top\delta_i(x).
\]
Applying Cauchy--Schwarz gives
\[
\left|\sum_{x\in\mathcal{S}_t}\sum_i
g_i(x)^\top\delta_i(x)\right|
\leq
B\sqrt{\operatorname{tr}((I-UU^\top)G_t)}.
\]
By the Ky Fan maximum principle, this bound is minimized when $U$ contains the top-$k$ eigenvectors of $G_t$, leaving the sum of the remaining eigenvalues. The full proof is
given in Appendix~\ref{app:theory}.

The first-order bound does not account for the curvature of the earlier-task loss. We therefore consider a local quadratic approximation under an isotropic activation-drift model. Let $\mathcal{K}(x)$ denote the Gauss--Newton matrix of the loss with respect to the module outputs for input $x$, and let $K_{\mathcal{S}_t}$ be the sum of its diagonal token blocks over inputs in $\mathcal{S}_t$. Define the local quadratic loss
\[
Q(\delta)
=
\frac{1}{2}\sum_{x\in\mathcal{S}_t}
\delta(x)^\top\mathcal{K}(x)\delta(x),
\]

\begin{proposition}[Second-order optimality]
Suppose the activation drift has zero mean, is uncorrelated across tokens and inputs, and satisfies $\mathbb{E}[\delta_i(x)\delta_i(x)^\top]=\sigma^2 I$.
Let $P$ be an orthogonal projector onto a $k$-dimensional subspace. Removing the component of the drift along $P$ reduces the expected quadratic loss by
\[
\mathbb{E}[Q(\delta)-Q((I-P)\delta)]
=
\frac{\sigma^2}{2}\operatorname{tr}(P K_{\mathcal{S}_t}).
\]
This reduction is maximized when $P$ projects onto the top-$k$ eigenvectors of $K_{\mathcal{S}_t}$. A uniformly random rank-$k$ projector captures $k/d$ of the total
expected reduction.
\end{proposition}

For cross-entropy loss with labels sampled from the model's predictive distribution, the expected gradient second-moment matrix equals $K_{\mathcal{S}_t}$. Thus, the leading
eigenspaces of the two matrices coincide in expectation. With observed labels, this correspondence is empirical rather than exact.

\begin{figure}[t!]
  \centering
  \includegraphics[width=\columnwidth]{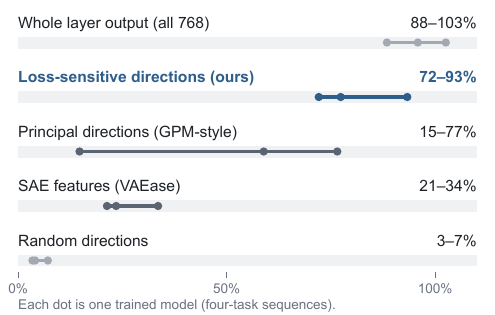}
  \caption{Share of the accuracy recovered by restoring the output of layer 8 of BERT within a subspace, pooled over the forgotten cases of four-task sequences. All subspaces except the whole layer output have 32 dimensions. The whole layer output is a reference (upper-bound) that requires the final model. The others are computed when the task ends, and only the eigenvectors of $G_t$ approach the reference.}
  \label{fig:patching}
\end{figure}

\section{Results}

\paragraph{Experimental setup.}
We evaluate the proposed approach on BERT-base~\citep{devlin2019bert}, Qwen3-1.7B-Base~\citep{yang2025qwen3} and ViT-B/16~\citep{dosovitskiy2021vit}. BERT is evaluated on sequences of four and seven GLUE tasks~\citep{wang2019glue} with 2{,}000 training examples per task, two task orders and three random seeds. Qwen3 is evaluated on Long
Sequence benchmark~\citep{wang2023olora} and TRACE~\citep{wang2023trace}, while ViT is evaluated on Split CIFAR-100 and ConCon~\citep{busch2025where}. Unless stated otherwise, the BERT experiments use layer $\ell=8$, the Qwen3 experiments use layer $\ell=14$, and the ViT experiments use layer $\ell=8$. These layer locations were selected empirically through layer-wise ablations, with the corresponding results reported in Appendix~\ref{app:depth}.

\subsection{Activation patching identifies loss-sensitive directions}

We use post-hoc activation-patching to measure how much earlier-task forgetting can be recovered by restoring selected activation directions. Let $h'^{(t)}$ and $h'^{(T)}$ denote the module outputs at the end of task $t$ and after the final task, respectively. For a direction matrix $U$, we patch the final activation as $h'_{\mathrm{patch}} = h'^{(T)} - \bigl(h'^{(T)}-h'^{(t)}\bigr)UU^\top$. We measure the fraction of lost accuracy recovered by $\rho(U) = \frac{A^U_{T,t}-A_{T,t}}{A_{t,t}-A_{T,t}}$, where $A^U_{T,t}$ is the accuracy after patching. This is a post-training diagnostic, not part of the learning procedure (Figure~\ref{fig:patching}).

\paragraph{Performance recovery across layers.}
With the BERT backbone frozen and an adapter placed at one layer at a time, the 32 loss-sensitive directions recover nearly 75-99\% of the lost accuracy across 77 forgotten cases, with 95\% pooled recovery. Random directions recover 10\% on average and the loss-sensitive directions account for 14--21\% of the adapter-induced activation drift. With all BERT layers fine-tuned, the directions at layer 8 recover 83\% of forgetting while restoring only 10\% of the activation drift. Across the evaluated layers, they contain just 7--12\% of the total drift (Appendix~\ref{app:depth}). The adapter sweep also identifies layer 8 as the strongest location for learning new tasks.

\subsection{Training-time constraints}
We evaluate whether constraining loss-sensitive directions during training improves retention across model families. On Qwen3-1.7B, the proposed method reduces average forgetting over 15 Long Sequence tasks from 9.6 to 7.5 percentage points, while improving final accuracy from 73.3\% to 75.7\% relative to the same model without the constraints. On ViT-B/16, it improves final accuracy on Split CIFAR-100 from 87.3\% to 90.7\% and reduces forgetting from 11.6 to 7.8 points. On the eight-task TRACE benchmark, it achieves 52.7\% final accuracy and 6.2 points of forgetting, compared with 50.3\% and 7.1 points for fine-tuning (Table~\ref{tab:results}). We include EWC and LwF as established reference methods alongside the matched fine-tuning comparisons (Table~\ref{tab:results}). These comparisons place our activation-level intervention in the context of established approaches to continual learning.

\paragraph{Subspace overlap across tasks.}
Across 162 unconstrained BERT task pairs, greater overlap between loss-sensitive subspaces is associated with greater earlier-task accuracy loss (Spearman $\rho=0.26$,
$p=8\times10^{-4}$). This association is positive at fine-tuned depths, while layer-wise correlations in the frozen-backbone sweep vary in sign
(Appendix~\ref{app:depth}).

\paragraph{Theory and network experiments.}
In a two-layer network, the local approximation closely matches the measured loss change in the lazy regime (0.0253 vs.\ 0.0252), but underestimates forgetting by
a factor of 2--4 in the rich regime Figure~\ref{fig:toy}. At equal storage, loss-sensitive projection yields much lower forgetting than GPM input projection (0.025 vs.\ 0.096). This illustrates both the explanatory value and the limitations of the local approximation as features change during learning.

\subsection{Continual Confounding}
We use strict ConCon to examine whether retaining performance on earlier tasks also preserves the shared rule when the confounding relation changes. Gradient projection improves accuracy on earlier confounded tasks from 81.5\% to 89.7\% relative to the same model without projection. Unconfounded accuracy remains similar (55.3\% vs.\ 54.8\%), whereas joint training reaches 88.1\%. These results distinguish retaining
performance on previously observed task distributions from generalizing when task-specific correlations change.

The selected directions show greater alignment with the confounder contrast than with the shared-rule contrast (0.15 vs.\ 0.11, against a random-subspace expectation of
0.042). The same ordering is observed across the other sequential methods. This alignment is descriptive and does not establish that the selected directions uniquely encode the confounder or causally determine predictions
(Appendix~\ref{app:concon} and Table~\ref{tab_app:concon}).

\section{Conclusion} 
We studied how changes in intermediate activations contribute to forgetting in continual learning. Task-loss gradients identify low-dimensional directions that are strongly associated with earlier-task errors, and constraining subsequent updates along these directions improves retention across the evaluated language and vision models. Our
theoretical analysis characterizes their first-order sensitivity, while experiments on a two-layer network show where the local approximation becomes less accurate as features change during learning. Finally, the ConCon results show that retaining performance on earlier tasks does not necessarily preserve the shared rule when task-specific correlations change.

\bibliography{references}

% =====================================================================
% APPENDIX: THEORY
% =====================================================================
\appendix
\setcounter{secnumdepth}{1}

\section{Theoretical Analysis}
\label{app:theory}

This appendix makes precise what the stored subspace optimises, and what protecting it does and does not guarantee. The analysis rests on one property of our setup. Once task $t$ has been learned, the mapping from the final activations to its output is fixed and every layer above $\ell+1$ is frozen. The loss of task $t$ can therefore increase in only two ways: the output $h'$ of the module at layer $\ell$ moves, or layer $\ell+1$ changes.

Lemma~\ref{lem:decomp} splits the increase exactly along these two routes. It also splits the movement of $h'$ into a part inside the stored subspace and a part outside it. Projection and the drift penalty act on the part inside. Proposition~\ref{prop:minimax} bounds the first-order damage that the part outside can still cause. It shows that the $k$ leading eigenvectors of $G_t$ make this worst case as small as possible, using only data of task $t$ at the end of task $t$. Corollary~\ref{cor:patch} expresses the restoration experiment of the Method section in the same terms. Lemma~\ref{lem:sgd} states the narrow condition under which projecting the gradient provably protects inputs that are not stored, and Remark~\ref{rem:adam} shows that our training procedure is outside it. The inequalities we use are classical. The contribution is to identify the quantity that the stored subspace optimises and to make every term of the decomposition measurable.

\subsection{Setting and Notation}
Fix an earlier task $t<T$ and an input $x$ of task $t$ with label $y$ and tokens $i=1,\dots,n$. For $s\in\{t,T\}$ let $H^{(s)}=(h'^{(s)}_1,\dots,h'^{(s)}_n)$ collect the outputs of the module at layer $\ell$ on $x$ when training on task $s$ has ended, as in the Method section. The drift of token $i$ is
\[
  \delta_i = h'^{(T)}_i - h'^{(t)}_i .
\]
Let $\phi^{(s)}(H)$ be the loss $\mathcal{L}_t$ of $(x,y)$ when the module output is set to $H$ and the layers above it take their parameters at the end of task $s$, with dropout disabled. Then $\phi^{(s)}(H^{(s)})$ is the loss of $x$ at the end of task $s$, and $\phi^{(t)}$ and $\phi^{(T)}$ differ only through layer $\ell+1$.%
\footnote{In the generative scheme, they also differ through the second dictionary after layer $\ell+1$.}
The gradient
\[
  g_i = \frac{\partial \phi^{(t)}}{\partial h'_i}\bigl(H^{(t)}\bigr)
\]
is the per-token gradient $g$ of the Method section.
% CHECK (authors): G_S = G_t holds exactly if G_t was computed with dropout off and true labels.
For a finite set $S$ of inputs of task $t$, we write
\[
  G_S = \sum_{x\in S}\sum_i g_i(x)\, g_i(x)^\top, \quad
  \|\delta\|_S^2 = \sum_{x\in S}\sum_i \|\delta_i(x)\|^2,
\]
so that $G_S = G_t$ when $S$ is the set of 1{,}000 inputs used by the method. Let $\lambda_1\ge\dots\ge\lambda_d\ge 0$ be the eigenvalues of $G_S$. Let $\lambda_{>k}(G_S)=\sum_{r>k}\lambda_r$ be the part of the total gradient energy $\tr G_S$ that the $k$ leading eigenvectors miss.

Throughout, $U\in\mathbb{R}^{d\times k}$ has orthonormal columns, and vectors are columns. Since $UU^\top$ is symmetric, $(I-UU^\top)v$ equals the row-vector expression $v(I-UU^\top)$ used in the Method section.

\subsection{Proof of the Loss Decomposition}

\begingroup
\renewcommand{\thelemma}{1}
\begin{lemma}[Loss decomposition, restated]\label{lem:decomp}
For every input $x$ of task $t$ and every $U$,
\begin{equation}\label{eq:decomp}
  \underbrace{\phi^{(T)}(H^{(T)})-\phi^{(t)}(H^{(t)})}_{\Delta\mathcal{L}_t(x)}
  = C_{\mathrm{up}} + C_U + C_\perp + R,
\end{equation}
where
\begin{align*}
  C_{\mathrm{up}} &= \phi^{(T)}(H^{(T)})-\phi^{(t)}(H^{(T)}), \\
  C_U &= \textstyle\sum_i g_i^\top UU^\top \delta_i, \\
  C_\perp &= \textstyle\sum_i g_i^\top (I-UU^\top)\,\delta_i, \\
  R &= \phi^{(t)}(H^{(T)})-\phi^{(t)}(H^{(t)})-\textstyle\sum_i g_i^\top\delta_i .
\end{align*}
If $\phi^{(t)}$ is twice continuously differentiable on the segment from $H^{(t)}$ to $H^{(T)}$, then
\begin{equation}\label{eq:remainder}
  R=\int_0^1 (1-s)\,\delta^\top\,\nabla^2\phi^{(t)}\bigl(H^{(t)}+s\,\delta\bigr)\,\delta\,ds .
\end{equation}
Here $\delta=(\delta_1,\dots,\delta_n)$, and $\nabla^2$ is the Hessian with respect to all token activations, including cross-token terms.
\end{lemma}
\endgroup

In the classification scheme all operations above the module are smooth. Examples are softmax attention, GELU, LayerNorm with $\epsilon>0$, affine maps and the cross-entropy. So \eqref{eq:remainder} applies. The thresholds of the second dictionary in the generative scheme make $\phi^{(t)}$ only piecewise smooth. Identity~\eqref{eq:decomp} still holds there.

\paragraph{Intuition.}
Lemma~\ref{lem:decomp} is exact bookkeeping for one example.
\begin{itemize}
  \item $C_{\mathrm{up}}$ is the effect of the change in layer $\ell+1$, evaluated on the final activations.
  \item The rest is what the old layers above see when $h'$ moves. A linear model of the old loss predicts $C_U$ for the movement inside $\mathrm{span}(U)$ and $C_\perp$ for the movement outside it.
  \item $R$ is what the linear model misses.
\end{itemize}
Projection and the drift penalty are designed to keep $C_U$ small. $C_\perp$ is not controlled directly, and Proposition~3 bounds it. Every term is signed. A negative $C_U$, for example, means that drift inside the subspace lowered the loss. Every term can be computed from the parameters at the end of tasks $t$ and $T$ and the input $x$.

\begin{proof}
Add and subtract $\phi^{(t)}(H^{(T)})$. The first difference is $C_{\mathrm{up}}$. By the definition of $R$, the second is $\sum_i g_i^\top\delta_i + R$. Writing $\delta_i = UU^\top\delta_i + (I-UU^\top)\delta_i$ gives \eqref{eq:decomp}. For \eqref{eq:remainder}, apply Taylor's theorem with integral remainder to $s\mapsto\phi^{(t)}(H^{(t)}+s\delta)$ on $[0,1]$.
\end{proof}

\begin{remark}[Choice of reference]\label{rem:reference}
The split depends on the reference. Expanding around the final upper map instead evaluates the change of layer $\ell+1$ at $H^{(t)}$ instead of $H^{(T)}$. The two upper-map terms then differ by
\[
  I = \phi^{(T)}(H^{(T)})-\phi^{(t)}(H^{(T)})-\phi^{(T)}(H^{(t)})+\phi^{(t)}(H^{(t)}),
\]
the interaction between the drift and the change of layer $\ell+1$. The activation terms differ by $-I$. The terms of \eqref{eq:decomp} are therefore contributions under a stated convention, not separate causes.
\end{remark}

\subsection{Optimality of the Stored Subspace}

\begin{proposition}[Worst-case first-order sensitivity]\label{prop:minimax}
Let $S$ be a finite set of inputs of task $t$.
\begin{enumerate}
  \item[(i)] For every displacement $\delta=(\delta_i(x))$ of the activations on $S$, not necessarily the drift,
  \begin{equation}\label{eq:cs}
  \begin{aligned}
    &\Bigl|\sum_{x\in S}\sum_i g_i(x)^\top (I-UU^\top)\,\delta_i(x)\Bigr| \\
    &\qquad\le \sqrt{\tr\bigl((I-UU^\top)G_S\bigr)}\;\bigl\|(I-UU^\top)\delta\bigr\|_S .
  \end{aligned}
  \end{equation}
  Equality holds when $(I-UU^\top)\delta$ is a scalar multiple of $(I-UU^\top)g$, jointly over all $x$ and $i$.
  \item[(ii)] $\tr\bigl((I-UU^\top)G_S\bigr)\ge\lambda_{>k}(G_S)$, with equality when the columns of $U$ are $k$ leading eigenvectors of $G_S$.
\end{enumerate}
Consequently, for every budget $B\ge0$,
\begin{equation}\label{eq:minimax}
  \min_{U}\ \max_{\substack{U^\top\delta_i(x)=0\ \forall x,i\\ \|\delta\|_S\le B}}
  \Bigl|\sum_{x\in S}\sum_i g_i(x)^\top\delta_i(x)\Bigr|
  = B\sqrt{\lambda_{>k}(G_S)} .
\end{equation}
The minimum is attained by the $k$ leading eigenvectors of $G_S$. When $S$ is the set of inputs from which $G_t$ is computed, these eigenvectors are the stored basis $U_t$.
\end{proposition}

\paragraph{Intuition.}
The method leaves the directions outside $\mathrm{span}(U)$ free for later tasks, but drift there still changes the loss of task $t$. Summed over $S$, its first-order effect is the left side of \eqref{eq:cs}, which is the sum of $C_\perp$ in Lemma~\ref{lem:decomp}.
\begin{itemize}
  \item Part~(i) caps this effect: (gradient energy of task $t$ left outside the subspace) $\times$ (size of the drift outside it). Drift aligned with the remaining gradients reaches the cap, so the cap cannot be improved without assumptions on the drift.
  \item Part~(ii) shows that the leading eigenvectors of $G_S$ leave the least gradient energy outside.
  \item Together, \eqref{eq:minimax} says that among all $k$-dimensional subspaces these eigenvectors minimise the worst-case first-order damage from drift of a given size outside the subspace.
\end{itemize}
This is the precise sense in which $U_t$ spans the directions along which a perturbation of $h'$ changes the loss of task $t$ the most. Moreover, $U_t$ is computed from data of task $t$ alone at the end of task $t$, which is exactly what a replay-free method can store. Drift during training is not adversarial, so the actual damage can be much smaller than the cap. The proposition therefore justifies the choice of directions but does not predict the amount of forgetting.

\begin{proof}
(i) Because $I-UU^\top$ is symmetric and idempotent, the left side equals $|\langle a,b\rangle|$ for the vectors
\[
  a=\bigl((I-UU^\top)g_i(x)\bigr)_{x,i},\qquad b=\bigl((I-UU^\top)\delta_i(x)\bigr)_{x,i},
\]
obtained by stacking all tokens of all inputs. By the Cauchy--Schwarz inequality, $|\langle a,b\rangle|\le\|a\|\,\|b\|$, with equality when $b$ is a multiple of $a$. Here $\|b\|=\|(I-UU^\top)\delta\|_S$ and
\[
\begin{aligned}
  \|a\|^2&=\sum_{x\in S}\sum_i g_i(x)^\top(I-UU^\top)g_i(x)\\
  &=\tr\bigl((I-UU^\top)G_S\bigr).
\end{aligned}
\]
(ii) We have $\tr((I-UU^\top)G_S)=\tr G_S-\tr(U^\top G_S U)$. By Ky Fan's maximum principle \cite{fan1949theorem}, $\tr(U^\top G_S U)\le\lambda_1+\dots+\lambda_k$, with equality for the leading eigenvectors.

For \eqref{eq:minimax}, a displacement with $U^\top\delta_i(x)=0$ satisfies $(I-UU^\top)\delta=\delta$. By (i), the inner maximum therefore equals $B\sqrt{\tr((I-UU^\top)G_S)}$. It is attained by $\delta=B\,a/\|a\|$, or by any $\delta$ if $a=0$. Minimising over $U$ with (ii) completes the proof.
\end{proof}

\begin{remark}[Scope]\label{rem:scope}
The maximum in \eqref{eq:minimax} ranges over arbitrary displacements, which need not be reachable by any update of the parameters. The proposition concerns only the first-order term $C_\perp$. It says nothing about $C_{\mathrm{up}}$, $R$, accuracy or total forgetting. Its optimality holds on the set $S$ from which $U$ is computed. On other inputs $E$ of task $t$, the stored $U_t$ need not minimise $\tr((I-U_tU_t^\top)G_E)$, and the gap to $\lambda_{>k}(G_E)$ measures how well the stored subspace transfers. Finally, the method protects the merged basis $U$ of all earlier tasks, which has more than $k$ columns. If $\mathrm{span}(U)\supseteq\mathrm{span}(U_t)$, both factors on the right of \eqref{eq:cs} can only decrease as later tasks add directions.
% CHECK (authors): confirm that merging appends U_t and re-orthonormalises (span preserved), not a truncated SVD.
\end{remark}

\paragraph{Second order.}
When the aggregate first-order term is small, the quadratic term can be informative about the change in loss. In a two-layer model trained next to its linearization the first-order bound is loose by a factor of 150 to 1{,}160, while the first- and second-order terms together correlate at 0.92 to 1.00 with the true change of the loss. For cross-entropy let $J_i(x)$ be the Jacobian of the logits with respect to $h'_i$ at $H^{(t)}$ and $p$ the predicted distribution. The diagonal blocks of the Gauss--Newton approximation of $\nabla^2\phi^{(t)}$ are $K_i(x) = J_i^\top(\mathrm{diag}\,p - pp^\top)J_i \succeq 0$. Let $K_S=\sum_{x\in S}\sum_i K_i(x)$ and consider the quadratic model $Q(\delta)=\tfrac12\sum_{x\in S}\delta(x)^\top K(x)\,\delta(x)$, where $K(x)$ is the full Gauss--Newton matrix of input $x$.

\begin{proposition}[Second-order optimality]\label{prop:second}
Suppose the drift has zero mean, is uncorrelated across tokens and inputs, and satisfies $\mathbb{E}[\delta_i\delta_i^\top]=\sigma^2 I$. Let $P$ be the orthogonal projector onto a $k$-dimensional subspace. Then
\begin{enumerate}
  \item[(i)] removing the component $P\delta$ reduces the expected quadratic loss by $\mathbb{E}\,Q(\delta)-\mathbb{E}\,Q\bigl((I-P)\delta\bigr)=\tfrac12\sigma^2\tr(PK_S)$,
  \item[(ii)] this reduction is maximal when $P$ projects onto the $k$ leading eigenvectors of $K_S$,
  \item[(iii)] a uniformly random $k$-dimensional subspace achieves the fraction $k/d$ of the total $\tfrac12\sigma^2\tr K_S$ in expectation,
  \item[(iv)] $K_S=\mathbb{E}_{y\sim p}[G_S]$, the second moment of the gradients with labels drawn from the model.
\end{enumerate}
\end{proposition}

\begin{proof}
(i) Cross-token terms vanish in expectation because the drift is uncorrelated across tokens, so $\mathbb{E}\,Q(\delta)=\tfrac12\sigma^2\tr K_S$. For $(I-P)\delta$ the same argument gives $\tfrac12\sigma^2\tr\bigl((I-P)K_S(I-P)\bigr)=\tfrac12\sigma^2\tr\bigl((I-P)K_S\bigr)$. The difference is $\tfrac12\sigma^2\tr(PK_S)$.
(ii) follows from Ky Fan's maximum principle~\citep{fan1949theorem} because $K_S\succeq 0$.
(iii) A uniformly random projector of rank $k$ satisfies $\mathbb{E}[P]=(k/d)I$.
(iv) $g_i=J_i^\top(p-e_y)$ and $\mathbb{E}_{y\sim p}[(p-e_y)(p-e_y)^\top]=\mathrm{diag}\,p-pp^\top$.
\end{proof}

Part~(iv) links the stored matrix to the curvature. $G_t$ uses the true labels and equals $K_S$ in expectation if the conditional label distribution matches the model distribution at each input~\citep{kunstner2019empirical}. The matrix of EFC draws the labels from the model and therefore estimates $K_S$ directly. Its leading subspace overlaps that of $G_t$ by 0.78 to 0.92 at layer 8, and both recover the same share of the lost accuracy. Part~(iii) predicts that random subspaces of rank 8, 32 and 128 recover about 1, 4 and 17\%, against the measured 1 to 6, 4 to 9 and 16 to 23\%. The assumption of isotropic drift is a simplification. With all layers fine-tuned, $U_t$ holds 10\% of the drift energy at layer 8, above $k/d \approx 4\%$, and still undoes 83\% of the forgetting.

\subsection{Activation Patching}
Activation patching replaces the final activations, token by token, by
\[
  H_U = H^{(T)} - UU^\top\delta .
\]
restoring the earlier activations inside $\mathrm{span}(U)$ only.

\begin{corollary}[Activation patching]\label{cor:patch}
For every input $x$ of task $t$,
\[
  \phi^{(T)}(H_U)-\phi^{(t)}(H^{(t)}) = C^{U}_{\mathrm{up}} + C_\perp + R^{U},
\]
where $C^{U}_{\mathrm{up}}=\phi^{(T)}(H_U)-\phi^{(t)}(H_U)$, and $R^{U}$ is the remainder of Lemma~\ref{lem:decomp} with $H_U$ in place of $H^{(T)}$. The loss recovered by restoration is
\[
\begin{aligned}
  &\phi^{(T)}(H^{(T)})-\phi^{(T)}(H_U) \\
  &\qquad= C_U + \bigl(C_{\mathrm{up}}-C^{U}_{\mathrm{up}}\bigr) + \bigl(R-R^{U}\bigr).
\end{aligned}
\]
The unrestored first-order term, summed over $S$, obeys \eqref{eq:cs} with $\delta$ the drift. Over $U\in\mathbb{R}^{d\times k}$:
\begin{itemize}
  \item the first factor of \eqref{eq:cs} is minimised by the $k$ leading eigenvectors of $G_S$;
  \item the second factor is minimised by the $k$ leading eigenvectors of the drift second moment $M_S=\sum_{x\in S}\sum_i\delta_i(x)\,\delta_i(x)^\top$.
\end{itemize}
% CHECK (authors): the main text says "principal directions of the change". Eckart--Young gives the
% uncentred second moment M_S; confirm whether the drift directions in the experiment were centred.
\end{corollary}

\paragraph{Intuition.}
Restoring along $U$ leaves the drift outside $\mathrm{span}(U)$ in place. Its first-order cost is again bounded by (gradient energy outside $U$) $\times$ (drift outside $U$). A subspace can make this product small in two ways:
\begin{itemize}
  \item The leading eigenvectors of $G_t$ remove most of the sensitivity, and they are available when task $t$ ends.
  \item The leading eigenvectors of the drift remove most of the drift, but they require the final model.
\end{itemize}
This is consistent with both families restoring most of the lost accuracy, and with only the first being usable without replay. The corollary does not rank the two families or predict the measured recoveries. Those recoveries concern accuracy, and they also contain $C_{\mathrm{up}}-C^{U}_{\mathrm{up}}$ and $R-R^{U}$.

\begin{proof}
Token by token, $H_U-H^{(t)}=(I-UU^\top)\delta$. Apply Lemma~\ref{lem:decomp} with $H_U$ in place of $H^{(T)}$. Since $UU^\top(I-UU^\top)=0$, the term inside $\mathrm{span}(U)$ vanishes. Since $(I-UU^\top)^2=I-UU^\top$, the term outside it equals $C_\perp$. This gives the first identity. Subtracting it from \eqref{eq:decomp} gives the recovered loss. The first factor is minimised by Proposition~\ref{prop:minimax}(ii). For the second factor, $\|(I-UU^\top)\delta\|_S^2=\tr((I-UU^\top)M_S)$, and the same argument applied to $M_S$ shows that its leading eigenvectors minimise it \cite{eckart1936approximation}.
\end{proof}

\subsection{When Projection Protects Unstored Inputs}

\begin{lemma}[Projected gradient descent on the decoder]\label{lem:sgd}
Suppose the following:
\begin{itemize}
  \item only $W_{\mathrm{dec}}$ is updated;
  \item it is updated by plain gradient descent on the task loss, using the projected gradient $(I-UU^\top)\,\partial\mathcal{L}/\partial h'$;
  \item its rows are not renormalised.
\end{itemize}
Then, after any number of steps, the total change $\Delta W_{\mathrm{dec}}$ satisfies $z\,\Delta W_{\mathrm{dec}}\,U = 0$ for every code $z\in\mathbb{R}^m$. Hence the component of $h'$ inside $\mathrm{span}(U)$ is unchanged on every input, including inputs of earlier tasks that are not stored.
\end{lemma}

\paragraph{Intuition.}
The decoder writes into $h'$ only through its rows. Projected gradient descent adds to each row only vectors orthogonal to $\mathrm{span}(U)$. So, whatever code an input produces, the decoder's output inside the subspace does not move. This is the exact mechanism behind the intuition that steering the gradient protects inputs that are not stored.

\begin{proof}
In the row notation of the Method section, $h'_i=h_i+\gamma(z_iW_{\mathrm{dec}}+b-h_i)$ for each token $i$ of a batch. Let $\bar g_i$ be the projected gradient of the loss with respect to $h'_i$, written as a row, so that $\bar g_iU=0$. A step of size $\eta$ changes the decoder by $\Delta W_{\mathrm{dec}}=-\eta\gamma\sum_i z_i^\top\bar g_i$. Hence
\[
  z\,\Delta W_{\mathrm{dec}}\,U=-\eta\gamma\sum_i (z z_i^\top)\,\bar g_iU=0 .
\]
The codes do not depend on $W_{\mathrm{dec}}$, so the same holds at every step and for their sum. On any input, the change of $h'$ is $\gamma\,z\,\Delta W_{\mathrm{dec}}$.
\end{proof}

\begin{remark}[Our training is outside this case]\label{rem:adam}
Each assumption of Lemma~\ref{lem:sgd} fails in our procedure.
% CHECK (authors): items (b)-(c) follow Algorithm 1 of the earlier draft.
\begin{itemize}
  \item[(a)] \emph{Adam.} Adam rescales each coordinate, so a gradient orthogonal to $U$ can give an update that is not. Take $d=3$, $U=(1,1,1)^\top/\sqrt3$, one latent with code $z=1$, and the projected gradient $(2,-1,-1)$, which is orthogonal to $U$. Up to Adam's $\epsilon$, its first step is proportional to $-(1,-1,-1)$, whose component along $U$ is $1/\sqrt3$.
  \item[(b)] \emph{Decoder.} The reconstruction loss also updates $W_{\mathrm{dec}}$ and is not projected, and the rows of $W_{\mathrm{dec}}$ are renormalised.
  \item[(c)] \emph{Other parameters.} The encoder, the thresholds, the gate and layer $\ell$ are also trained. They change $z$ and $h$ on inputs of earlier tasks, and through them the component of $h'$ inside $\mathrm{span}(U)$.
  \item[(d)] \emph{Drift penalty.} The drift penalty is measured on inputs of the current task. Small drift inside the subspace on these inputs does not bound the drift on inputs of earlier tasks, unless the current inputs cover them.
\end{itemize}
A non-zero $C_U$ should therefore be expected and measured. These failures motivate the drift penalty but do not certify it.
\end{remark}

\subsection{Measuring the Decomposition}
% TODO: results pending. Needs the checkpoints at the end of every task, the stored U_t,
% held-out inputs of each task, and an unprotected baseline run.
Every term of Lemma~\ref{lem:decomp} can be computed from inputs of task $t$ and the parameters at two points: the end of task $t$ and the end of training. This analysis is performed after training. It is separate from the learner, which never sees data of earlier tasks.

Take held-out inputs $E$ of task $t$, with $U_t$ frozen at the end of task $t$. The quantities to report are:
\begin{itemize}
  \item[(a)] the signed means of $C_{\mathrm{up}}$, $C_U$, $C_\perp$ and $R$;
  \item[(b)] the size of $R$ relative to $\phi^{(t)}(H^{(T)})-\phi^{(t)}(H^{(t)})$, which measures how well the first-order picture holds;
  \item[(c)] the three factors of $C_\perp$, kept separate: the gradient energy outside $U_t$, the drift outside $U_t$, and their alignment;
  \item[(d)] the gap between $\tr((I-U_tU_t^\top)G_E)$ and its optimum $\lambda_{>k}(G_E)$.
\end{itemize}
A large $C_{\mathrm{up}}$ indicates a change in layer $\ell+1$, not a failure of the constraint at layer $\ell$. A large $R$ marks a limit of the first-order picture.

\subsection{Relation to Prior Analyses}
Orthogonal-gradient methods restrict updates in the space of parameters~\citep{farajtabar2020ogd,saha2021gpm}. Analyses in the neural tangent kernel regime bound forgetting under a linearization of the whole network~\citep{doan2021ntk}. Our statements concern the activations of one layer, make no assumption on the training regime and are evaluated on actual checkpoints. \citet{anthes2025keep} split the drift at the layer before the readout into the range and the null space of the readout. Related uses of output null spaces distinguish task-relevant and task-irrelevant population activity in neuroscience~\citep{kaufman2014null}. Lemma~\ref{lem:decomp} applies the same bookkeeping at an intermediate layer, where the map above also changes ($C_{\mathrm{up}}$) and is non-linear ($R$). $G_t$ is an active-subspace matrix~\citep{constantine2015active} of the loss of task $t$ with respect to $h'$ and the gradient-side Kronecker factor of K-FAC~\citep{martens2015kfac} at this site. A related use of the K-FAC gradient factor analyzes memorization in weight space~\citep{merullo2025spectrum}, but does not study continual forgetting.

\paragraph{What is not claimed.}
\begin{itemize}
  \item We do not explain why $G_t$ concentrates in a few directions, nor claim that it approximates the Fisher information.
  \item We give no guarantee on accuracy or on the number of tasks, and none that a projected step decreases the loss of the current task.
  \item The terms of Lemma~\ref{lem:decomp} are not causal shares.
  \item We do not claim that the drift penalty is necessary or sufficient.
\end{itemize}

\begin{table*}[!t]
\centering
\small
\setlength{\tabcolsep}{4pt}
\begin{tabular}{lcccccc}
\toprule
 & \multicolumn{2}{c}{BERT, GLUE} & \multicolumn{2}{c}{Qwen3, Long Sequence} & Qwen3, TRACE & ViT, Split CIFAR-100 \\
Method & 4 tasks & 7 tasks & 4 tasks & 15 tasks & 8 tasks & 10 tasks \\
\midrule
Fine-tuning & 71.4 / 2.6 & 68.3 / 8.5 & 73.5 / 8.5 & 71.2 / 12.2 & 50.3 / 7.1 & 81.9 / 17.6 \\
EWC & 71.7 / 2.0 & 70.6 / 5.5 & \textbf{78.9} / 0.6 & 78.8 / 0.1 & 48.0 / $-0.3$ & 85.0 / 14.0 \\
LwF & 71.5 / 2.0 & 71.8 / 3.8 & 75.9 / 5.4 & 74.0 / 9.2 & \textbf{53.9} / 3.3 & \textbf{95.2} / 2.3 \\
EFC & 69.0 / 1.6 & 69.8 / 2.4 & -- & -- & -- & -- \\
LoRA & -- & -- & 60.2 / 24.2 & 61.0 / 20.5 & 31.1 / 24.9 & -- \\
\midrule
No constraint (same model) & 71.7 / 3.2 & 69.3 / 8.8 & 73.8 / 8.1 & 73.3 / 9.6 & -- & 87.3 / 11.6 \\
Random directions & 71.9 / 3.1 & 69.4 / 8.6 & -- & -- & -- & -- \\
Principal directions & 72.2 / 2.1 & 69.6 / 7.9 & -- & -- & -- & -- \\
SAE-feature drift penalty & 71.7 / 3.3 & 69.4 / 8.5 & -- & -- & -- & -- \\
Gradient projection + drift penalty (layer $\ell$) & 72.5 / 1.6 & 70.2 / 7.0 & 74.7 / 6.8 & 75.7 / 7.5 & 52.7 / 6.2 & 90.7 / 7.8 \\
Method + Guide at layer $\ell{+}1$ & \textbf{72.7} / 1.1 & \textbf{72.2} / 3.7 & 78.6 / 2.8 & \textbf{79.3} / 3.2 & 52.1 / 5.5 & 42.1 / 61.0 \\
\bottomrule
\end{tabular}
\caption{Final accuracy (\%) / forgetting (percentage points per earlier task). Forgetting is $A_{j,j}-A_{T,j}$, so a negative value indicates backward transfer. BERT entries average six runs (three seeds and two orders). Qwen3 Long Sequence entries average three orders, with nine runs for EWC and the variant with Guide at layer $\ell{+}1$. TRACE and ViT entries average two orders. Rows below the line use the same model with the inserted module. The SAE-feature penalty constrains Fisher-weighted feature drift. The best final accuracy in each column is bold.}
\label{tab:results}
\end{table*}

\section{Forgetting Across Depth}
\label{app:depth}
Table~\ref{tab:depthft} gives the analysis with all twelve layers of BERT fine-tuned on four GLUE tasks (one seed, both task orders). The run reproduces the earlier fine-tuning of all layers (final accuracy 72.4\% against 72.3\%). Each row reports a separate intervention with the final downstream weights. Differences between rows need not be additive layer contributions.

\begin{table}[h]
\centering
\small
\setlength{\tabcolsep}{3pt}
\begin{tabular}{rccccc}
\toprule
Layer & Whole layer & Loss-sensitive & Random & Drift in $U_t$ & mKNN \\
\midrule
0 & $-2$ & $-5$ & 1 & 12 & 0.95 \\
2 & 5 & 6 & $-1$ & 9 & 0.90 \\
4 & 27 & 4 & $-1$ & 9 & 0.85 \\
6 & 54 & 42 & 9 & 9 & 0.79 \\
8 & 92 & 83 & 12 & 10 & 0.68 \\
10 & 101 & 106 & 12 & 11 & 0.55 \\
11 & 100 & 100 & 10 & 7 & 0.39 \\
\bottomrule
\end{tabular}
\caption{All twelve layers of BERT fine-tuned. Share of forgetting (\%) undone by restoring the output of layer $\ell$ in full, along its 32 loss-sensitive directions and along 32 random directions, the share of the drift energy inside the loss-sensitive directions (\%), and the mutual nearest-neighbour agreement ($k = 10$) between the mean-pooled activations of each earlier task before and after later training.}
\label{tab:depthft}
\end{table}

The frozen sweep below places an adapter at one layer at a time.
Table~\ref{tab:depth} gives the sweep over all twelve layers of BERT. An adapter is placed after one layer and trained on four GLUE tasks while the rest of BERT stays frozen, with three seeds per layer. Because only the adapter changes, restoring its whole output undoes all of the forgetting by construction. The question is how much of it the 32 loss-sensitive directions carry. At every layer they undo most of it while holding a small share of the drift. Few cases forget at layer 11, where the classifier reads only $C-1$ directions. The same sweep gives the highest accuracy of each new task at layer 8 (71.4\%) and the highest final accuracy at layers 7 to 9, which motivates $\ell = 8$. The overlap between the loss-sensitive directions of two tasks relates to forgetting with a sign that varies across layers in this frozen setting, unlike the positive relation in the fine-tuned block.

\begin{table}[h]
\centering
\small
\setlength{\tabcolsep}{3pt}
\begin{tabular}{rrcccc}
\toprule
Layer & Cases & Loss-sensitive & Random & Drift in $U_t$ & Overlap $\rho$ \\
\midrule
0 & 7 & 105 & 4 & 20 & $+0.27$ \\
1 & 9 & 96 & 27 & 18 & $+0.06$ \\
2 & 8 & 93 & 17 & 18 & $-0.47$ \\
3 & 5 & 75 & 6 & 17 & $-0.66$ \\
4 & 6 & 95 & 15 & 17 & $-0.68$ \\
5 & 6 & 90 & 5 & 14 & $-0.30$ \\
6 & 7 & 108 & 7 & 15 & $+0.00$ \\
7 & 6 & 101 & 18 & 21 & $-0.05$ \\
8 & 9 & 91 & $-3$ & 18 & $-0.54$ \\
9 & 6 & 107 & 40 & 18 & $-0.35$ \\
10 & 6 & 98 & 2 & 17 & $-0.39$ \\
11 & 2 & 100 & 12 & 5 & $-0.28$ \\
\midrule
All & 77 & 95 & 10 & -- & -- \\
\bottomrule
\end{tabular}
\caption{Frozen BERT with an adapter at one layer. Share of forgetting (\%) undone by restoring the adapter's output along its 32 loss-sensitive directions and along 32 random directions, pooled over the forgotten cases of three seeds, the share of the drift energy inside the loss-sensitive directions (\%), and the Spearman correlation between the overlap of two tasks' directions and the points the earlier task loses (18 pairs per layer).}
\label{tab:depth}
\end{table}

\section{ConCon with a Shared Head}
\label{app:concon}
With the shared head of the original protocol, every task updates the same classifier. The head itself is then overwritten, so constraining the block 8 activations cannot preserve earlier-task accuracy. Their accuracy after the third task is 50.8 and 53.2\% with gradient projection and the activation-drift penalty, 52.6 and 57.0\% with fine-tuning, 53.3 and 58.4\% with EWC and 69.4 and 77.1\% with LwF. Unconfounded accuracy is 50.7 to 57.1\% for every method. The loss-sensitive subspace again holds more of the confounder contrast than of the rule contrast in every model (0.12 to 0.30 against 0.11 to 0.17). On the disjoint variant joint training stays at chance (50.5\%), as reported by~\citet{busch2025where}.

\begin{table}[!htbp]
\centering
\scriptsize
\setlength{\tabcolsep}{2pt}
\begin{tabular}{p{0.35\columnwidth}cccc}
\toprule
Method & \shortstack{Earlier\\tasks} & \shortstack{Unconf.\\accuracy} & \shortstack{Confounder\\in $U_t$} & \shortstack{Rule\\in $U_t$} \\
\midrule
Joint (reference) & -- & \textbf{88.1} & -- & -- \\
Fine-tuning & 73.3 & 54.6 & 0.35 & 0.19 \\
EWC & 70.7 & 55.9 & 0.35 & 0.19 \\
LwF & \textbf{99.8} & 52.1 & 0.36 & 0.15 \\
Same model, no gradient projection & 81.5 & 54.8 & 0.16 & 0.13 \\
Gradient projected & 89.7 & 55.3 & 0.15 & 0.11 \\
\bottomrule
\end{tabular}
\caption{ConCon (strict) on ViT-B/16 with per-task heads and three seeds. Earlier tasks gives the accuracy of the first two tasks on their confounded test sets after the third, and Unconfounded the accuracy on the unconfounded test set averaged over the heads. The last two columns give the share of the confounder contrast and of the rule contrast at block 8 that lies inside the loss-sensitive subspace of each task (chance 0.042).}
\label{tab_app:concon}
\end{table}

\section{Ablations and Additional Controls}
\label{app:ablations}

This appendix collects the ablations that isolate the components and design choices of the retention analysis. The four-task and seven-task BERT results below are means over six runs unless noted otherwise.

\paragraph{Gradient projection and activation-drift penalty.}
The method names its two components Guide and Protect. Guide projects the task gradient away from stored directions. Protect penalizes output drift along those directions. In the matched BERT ablations, Guide alone gives final accuracy and forgetting of 72.5 / 1.8 on four tasks and 70.5 / 6.8 on seven tasks. The full configuration with gradient projection and the activation-drift penalty gives 72.5 / 1.6 and 70.2 / 7.0. Thus the training-time gradient projection accounts for most of the gain, while the additional drift penalty has a small, sequence-dependent effect. The configuration without either constraint gives 71.7 / 3.2 and 69.3 / 8.8.

\paragraph{Number of stored directions.}
Reducing the number of stored directions from 32 to 8 gives 72.7 final accuracy with 1.7 points of forgetting on four tasks, and 70.7 with 6.9 points of forgetting on seven tasks. With 16 directions the corresponding results are 72.7 / 1.7 and 70.9 / 6.5. With 32 directions they are 72.5 / 1.6 and 70.2 / 7.0. Within these runs, increasing storage beyond eight directions yields no consistent retention gain.

\paragraph{Choice of basis.}
At equal rank 32, the BERT ablations compare loss-sensitive directions with principal directions and random directions. The four-task final accuracy / forgetting values are 72.5 / 1.6, 72.2 / 2.1, and 71.9 / 3.1, respectively. On seven tasks they are 70.2 / 7.0, 69.6 / 7.9, and 69.4 / 8.6. Penalizing drift along the 32 SAE features gives 71.7 / 3.3 on four tasks and 69.4 / 8.5 on seven tasks. These comparisons test whether the retention effect follows from the loss-selected basis rather than from constraining an arbitrary low-dimensional representation.

\paragraph{Adapter architecture.}
Replacing the sparse autoencoder with a dense MLP while keeping the direction constraint gives 72.1 / 2.2 on four tasks and 70.6 / 6.3 on seven tasks. This control indicates that the direction-based constraint does not require a sparse decoder. Without the direction constraint, however, the dense MLP has greater forgetting than the VAEase adapter in the three-seed frozen-BERT comparison, with BWT of $-4.79$ versus $-3.06$. The adapter architecture and the retention constraint therefore affect different parts of the result.

\paragraph{Additional Guide site.}
Applying Guide at layer $\ell+1$ in addition to layer $\ell$ gives 72.7 / 1.1 on four-task BERT sequences and 72.2 / 3.7 on seven-task sequences, compared with 72.5 / 1.6 and 70.2 / 7.0 for the single-site configuration. The same extension does not transfer uniformly across model families. In the reported ViT runs, it reduces final accuracy to 42.1 and increases forgetting to 61.0, compared with 90.7 and 7.8 for the single-site configuration. We include this result as a boundary condition on the additional-site intervention.

\paragraph{Mixed task types.}
On sequences combining classification, regression, and tagging tasks, the three-condition comparison reports that the configuration with gradient projection and the activation-drift penalty improves final performance by 6.0 points over fine-tuning across six runs. This result tests transfer of the intervention across task losses and output structures.

\paragraph{Early SAE-feature constraints.}
In the initial frozen-BERT experiments, 97\% of the features active for a new task were already active for earlier tasks. Penalizing changes to feature coefficients yielded mean BWT of $-3.06$ without the penalty and $-3.11$ with it. Penalizing drift along the union of features assigned to earlier tasks worsened mean BWT to $-4.91$. These findings motivated the later comparison with loss-sensitive directions. They are reported as motivation for the direction analysis, not as evidence that feature-level constraints are ineffective in general.

\section{Baseline Comparison Details}
\label{app:baselines}
Table~\ref{tab:results} reports final accuracy and forgetting for the proposed constraint and standard continual-learning baselines. EWC~\citep{kirkpatrick2017ewc} has the lowest forgetting on Long Sequence, while LwF~\citep{li2016lwf} has the highest final accuracy on TRACE and Split CIFAR-100. In some settings, lower forgetting coincides with lower accuracy on new tasks. EWC learns TRACE to 47.7\% against 56.6 to 58.1\% for fine-tuning, LwF, and the proposed constraint. EFC~\citep{magistri2024efc} learns the GLUE tasks to 70.2 and 71.8\% against 73.0 to 76.3\%. EFC and our gradient projection with activation-drift penalty target nearly the same directions but constrain changes differently. EFC penalizes drift along a $d \times d$ matrix of the final features, while our method stores $k \times d$ numbers per task and projects updates at an intermediate layer. Adding gradient projection at layer $\ell+1$ further reduces forgetting on BERT and Qwen3 but substantially degrades ViT performance in these runs, for reasons we have not identified.

\section{Experimental Details}
\label{app:details}
All runs use Adam. On BERT, layers 8 and 9 are trained at learning rate $2\times10^{-5}$ for 10 epochs per task on 2{,}000 examples. The gate is trained at $10^{-2}$, the anchor on layer $\ell$ has weight 0.5 and the sparse autoencoder has $m = 3{,}072$ features pre-trained on WikiText. The method uses $k = 32$ eigenvectors per task computed from 1{,}000 training inputs and a drift budget of 0.05. EWC is online with $\lambda = 10^5$, LwF uses $\alpha = 1$ and temperature 2, and EFC uses $\lambda = 10$ and $\eta = 0.01$. On Qwen3 layers 14 and 15 are trained. TRACE uses 5{,}000 examples per task with batch size 128, and Long Sequence uses the full task files. EWC ($\lambda = 10^6$) and LwF ($\alpha = 0.1$) were tuned on the evaluation split of TRACE, and LoRA uses rank 8 on the query and value projections at learning rate $10^{-4}$. ViT-B/16 trains blocks 8 and 9 on images resized to 224 pixels and uses the BERT strengths of EWC and LwF without tuning. Code will be released upon publication.

\end{document}